%% file: paper.tex
\documentclass[11pt]{article}
\usepackage[preprint]{acl}
\usepackage{times}
\usepackage{latexsym}
\usepackage[T1]{fontenc}
\usepackage[utf8]{inputenc}
\usepackage{microtype}
\usepackage{graphicx,booktabs}
\usepackage{amsmath,amssymb,amsthm}
\usepackage{algorithm,algorithmic}
\newtheorem{theorem}{Theorem}
\newtheorem{proposition}[theorem]{Proposition}
\newtheorem{corollary}[theorem]{Corollary}
\newcommand{\TV}{\operatorname{TV}}

\newcommand{\Prb}{\mathbb P}
\newcommand{\E}{\mathbb E}

\title{Parity Replay: Recovering Unfiltered Rollouts from\\ Filtered LLM Self-Training Logs}

\author{Bo Li\thanks{Corresponding author.} \\
  Arizona State University \\
  \texttt{boliz@asu.edu} \And
  Jiyu Wei \\
  Zhejiang University \\
  \texttt{weijiyu@zju.edu.cn} \And
  Zhanjie Zhang \\
  Zhejiang University \\
  \texttt{cszzj@zju.edu.cn}}

\begin{document}
\maketitle

\begin{abstract}
Reinforcement learning with verifiable rewards (RLVR) is widely used to improve the reasoning of large language models (LLMs), and popular pipelines keep only rollout groups that contain both correct and incorrect answers.
We show that the resulting training logs suffer from survivorship bias. A group for a hard problem survives only because it contains a rare correct answer, so analyses that subsample stored rollouts overestimate how often the model succeeds.
On two public math archives, uniformly subsampling eight of sixteen stored responses understates the rate of zero-gradient groups by 5.50 and 10.68 percentage points, and prioritized replay by 16.80 and 27.04.
We propose Parity Replay, a training-free rule that returns a random half of a group whenever the discarded half contains an odd number of correct answers.
It reduces the error to 0.29 and 0.43 points, and we prove that half a group is the largest fraction any rule can replay as fresh samples.
On held-out HumanEval tasks, it cuts the bias of pass@8 under stronger tests from $+4.6$ and $+6.8$ points to $-0.2$.
\end{abstract}

\begin{figure*}[t]
\centering\includegraphics[width=.9\textwidth]{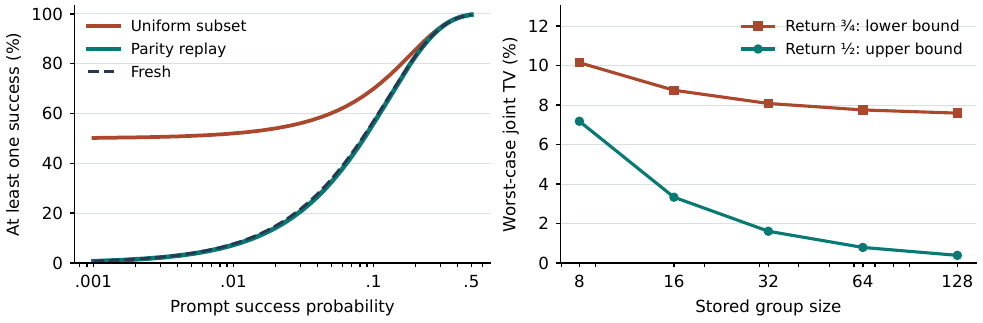}
\caption{Left: after filtering at $G=16$, uniform subsampling overstates the chance of finding a correct answer in eight tries on a hard prompt, while the Parity Replay and fresh curves nearly coincide. Right: the upper bound for returning half of a group and the lower bound for returning three quarters.}
\label{fig:threshold}
\end{figure*}

\section{Introduction}
\label{sec:intro}
Reinforcement learning with verifiable rewards (RLVR) has become a standard way to improve the reasoning ability of large language models (LLMs). In each round, the model samples a group of solutions to every problem, a verifier labels each solution as correct or incorrect, and a group-based policy-gradient method such as GRPO trains on the labeled groups. Because a group whose answers are all correct or all wrong yields no gradient, many pipelines keep only the mixed groups. Dynamic sampling in DAPO refills each batch with such groups \citep{dapo}, and current training frameworks expose this filter together with dumps of the accepted data \citep{slime,nemo,roll}.

The logs of one round are then reused. Practitioners inspect them to evaluate the training data, to estimate how much learning signal or compute the next round will need, and to replay stored responses during training \citep{yoo2026,popo}. However, a filtered log suffers from \emph{survivorship bias}. For example, suppose that a trainer generates sixteen solutions to one hard problem and keeps the group because the verifier observed both rewards. On a sufficiently hard problem, the retained group almost always contains exactly one correct solution. If an analyst subsamples eight of the sixteen stored solutions, this solution is kept with probability one half, whereas eight new attempts would almost surely all fail, as Figure~\ref{fig:threshold} illustrates.

We measured this bias on public rollouts of Qwen2.5-Math-1.5B. Uniform subsampling of retained groups understated the rate of groups that give a zero gradient by 5.50 percentage points and overestimated the number of tokens sent to training by 7.6\%. A prioritized replay rule designed for training \citep{yoo2026} overestimated the token volume by 22.1\%.

To deal with this problem, we propose \textbf{Parity Replay}. The rule splits a stored group into two random halves and returns one half only if the discarded half contains an odd number of correct answers; otherwise, it splits the same group again. It needs only the stored record indices and verifier labels, so it requires no model calls, no estimate of the problem difficulty and no new labels. We prove that the returned half is distributed almost exactly like fresh unfiltered samples for every problem difficulty, and that no rule can return more than half of a group with this property.

Our contributions can be summarized as follows:
\begin{itemize}
\setlength{\itemsep}{0pt}
\item We identify the survivorship bias of filtered RLVR logs and measure it on real math rollouts of base and RL-trained models and on code generations in Section~\ref{sec:exp}.
\item We propose Parity Replay, a training-free rule that needs only the verifier labels, and prove that it replays half of each retained group with worst-case error of about $1/(2G)$ for groups of size $G$. Section~\ref{sec:method} presents the rule.
\item We prove that one half is the largest fraction that any rule can recover, that exact replay requires occasional abstention, and we certify the optimal error for small groups in Section~\ref{sec:beyond}.
\item We compare Parity Replay with uniform and prioritized replay on success counts, token budgets and training updates, and we show on code generation that the replayed programs answer a question that was not asked when the log was filtered. We also report the settings in which the method does not help.
\end{itemize}

\section{Related Work}
\label{sec:related}
\paragraph{Filtering and replay in RLVR.}
Several methods reuse filtered rollouts for training. \citet{yoo2026} replay individual rollouts with large absolute advantages, and \citet{popo} replace ineffective groups with stored effective groups while limiting the resulting off-policy gap. Other work corrects the bias that selection introduces into gradient estimates through importance or inclusion-probability weighting \citep{dppo,pair}. These methods aim at training utility or unbiased gradients. By contrast, we ask which questions about fresh sampling a filtered log can still answer, and we replay existing records so that their joint distribution approximates fresh unfiltered rollouts.

\paragraph{Splitting and simulating samples.}
Data thinning and data fission split an observation into independent parts \citep{neufeld,dharamshi,fission}. Our setting differs because the input has already been selected, and a rule must return existing records from every selected group. In the comparison of statistical experiments \citep{blackwell,lecam}, our objective is a restricted deficiency. Sample amplification \citep{axelrod,axelrod2022} studies the opposite direction, in which iid samples are turned into a larger set. The exactness question is related to unbiased estimation in truncated binomial families \citep{trunc} and to Bernoulli factories \citep{keane,nacu,holtz}, in which further independent coin tosses are available, whereas our rule sees only one conditioned group of fixed size.

\section{Survivorship Bias in Filtered Logs}
\label{sec:setup}
We fix one prompt and a checkpoint. A complete response $X$ has law $P$ and a binary verifier reward $Y(X)$ with unknown mean $0<p<1$. From $G$ iid responses we form the number of correct responses $K=\sum_iY(X_i)$. The filter keeps the group only on the event $E=\{0<K<G\}$, and we denote the law of a retained group by $S_P$. A replay rule $H$ is a randomized map from a retained group to $m$ distinct stored indices, and it returns the corresponding ordered records. The rule must return on every retained group and cannot generate new text. We measure its error by
\[
 d(G,m)=\inf_H\sup_P\TV\!\left(H S_P,\,P^m\right),
\]
where $P^m$ denotes the joint law of $m$ independent fresh responses, and $\TV$ is the total variation distance, that is, the largest difference in the probability of any event. A small value therefore bounds the error of every bounded statistic of the $m$ returned responses, such as the probability that at least one of them is correct, without fixing the statistic in advance.

The supremum over $P$ is essential. For a fixed $p$, keeping all records incurs error exactly $p^G+(1-p)^G$, which vanishes as $G$ grows. The bias concentrates on prompts that are very hard or very easy for the current model, where almost all retained groups contain a single minority response. A useful guarantee must therefore hold uniformly over $p$.

\section{Parity Replay}
\label{sec:method}
\begin{algorithm}[t]
\caption{Parity Replay}
\label{alg:parity}
\begin{algorithmic}[1]
\REQUIRE retained group of $G$ responses with verifier labels $y_1,\dots,y_G$, where $G$ is a multiple of four
\REPEAT
\STATE draw a uniformly random ordered subset $S$ of $G/2$ indices
\STATE $c\leftarrow\sum_{i\notin S}y_i$
\UNTIL{$c$ is odd}
\STATE \textbf{return} the responses indexed by $S$, in order
\end{algorithmic}
\end{algorithm}

Algorithm~\ref{alg:parity} states the rule. Equivalently, an implementation can sample the number of correct responses to return from the hypergeometric law restricted to this parity, sample uniformly within each reward class, and shuffle. The mean number of attempts is about two.

\paragraph{Why it works.}
Consider an unfiltered group that is split into two halves before the rewards are observed. The two halves are independent, so conditioning on an event that concerns only the discarded half leaves the returned half distributed as fresh draws. The event that the discarded half has an odd number of correct answers is such an event. Moreover, because this half has even size, an odd count means that it contains both rewards, so the whole group passes the filter. Our rule imitates this ideal procedure on a stored group. The only discrepancy is that a stored group with $k$ correct answers is accepted with probability $r_k$ at each attempt instead of being reweighted by $r_k$, and $r_k$ stays within $1/(2(G-1))$ of one half for every $k$. For $k=1$, the rule always discards the single correct answer, and this removes the survivorship bias on hard prompts.

\begin{theorem}[Recoverable fraction]\label{thm:main}
Let $G$ be a multiple of four and $m=G/2$. Put $a=(1-1/(G-1))/2$ and $b=(1+1/(G-1))/2$. Then
\[
 d(G,m)\leq\frac{\sqrt b-\sqrt a}{\sqrt b+\sqrt a}
       \sim\frac{1}{2G}.
\]
Smaller outputs inherit the bound. For general $G$, $m=2\lfloor G/4\rfloor$ is achievable with vanishing error as $G$ grows. For any sequence with $m/G\to r>1/2$, $\liminf d(G,m)>0$.
\end{theorem}

\paragraph{Proof sketch.}
Mark the two halves with opposite signs. The expected product of the signs at the $k$ correct answers is a central Krawtchouk coefficient \citep{griffiths}, which gives $1-2r_k=[z^k](1-z^2)^{G/2}/\binom Gk$. This quantity vanishes at odd $k$, and its largest magnitude over $0<k<G$ is $1/(G-1)$, attained at $k=2$ and $k=G-2$, so $a\le r_k\le b$. A likelihood tilt with values in $[a,b]$ changes total variation by at most $(\sqrt b-\sqrt a)/(\sqrt b+\sqrt a)$, and passing the tilted and the ideal count laws through the same output kernel gives the bound. The full proof is given in Appendix~\ref{app:proofs}. At $G=16$, the theorem guarantees a total variation error of at most $3.34\%$ for every problem difficulty, and the measured worst case of Parity Replay is about $1.39\%$.

\paragraph{Why not more than half.}
For a very hard prompt, a retained group almost surely contains exactly one correct answer, whereas fresh draws are almost surely all wrong. A rule that is accurate on such prompts must therefore almost never return the single correct answer of such a group. With $p=\lambda/G$, these groups make up a fraction $\lambda/(e^\lambda-1)\approx1-\lambda/2$ of the retained groups, so the rule returns no correct answer with probability at least about $1-\lambda/2$. By contrast, $m=rG$ fresh draws contain no correct answer with probability $e^{-r\lambda}\approx1-r\lambda$. The two probabilities can agree only if $r\le1/2$. For example, at $G=64$ the error of returning half is below $0.80\%$, whereas every rule that returns three quarters has worst-case error above $7.75\%$. This lower bound holds even for rules that are allowed to synthesize new records.

\begin{corollary}[Exact replay with occasional abstention]\label{cor:abstain}
After constructing the parity output, release it with probability $r_K/b$. At a fixed represented prompt its law conditional on release is exactly $P^m$, and its release probability is at least $(G-2)/G$.
\end{corollary}
At $G=16$, a practitioner can therefore choose between an answer on every retained group with a small error and an exact answer on at least $87.5\%$ of the groups. For a group size that is not a multiple of four, the rule is applied to $4\lfloor G/4\rfloor$ randomly chosen positions, at an extra cost of at most $3/G$, as shown in Appendix~\ref{app:round}.

\subsection{Beyond Parity}
\label{sec:beyond}
\begin{theorem}[Finite exact obstruction]\label{thm:exact}
For even $G\ge2$, no parameter-free rule can always return even one exactly unfiltered Bernoulli outcome. For odd $G\ge3$, exactly one full trajectory can be returned with its unfiltered law, and two independent outcomes cannot. The impossibilities also hold when arbitrary synthesized binary outputs are allowed.
\end{theorem}
Hence some error or some abstention is unavoidable at the group sizes used in practice. To find the smallest error for a fixed group size, we solved a linear program over count kernels and certified the optimal error with exact rational arithmetic. Table~\ref{tab:opt} reports the results, and Appendix~\ref{app:lp} describes the program. At $16\to8$, this size-specific kernel has a worst-case error of at most $0.517\%$, about a third of that of Parity Replay.

\begin{table}[t]
\centering\small
\begin{tabular}{crrr}\toprule
Stored $\to$ returned & Lower & Upper & Parity\\\midrule
$8\to4$   &1.131&1.149&2.95\\
$8\to6$   &10.141&10.165&---\\
$16\to8$  &0.429&0.517&1.39\\\bottomrule
\end{tabular}
\caption{Certified intervals for the optimal worst-case joint TV (\%). The last column is the worst error of Parity Replay on a grid of success probabilities.}
\label{tab:opt}
\end{table}

\begin{proposition}[Half-rate converse]\label{prop:order}
For every even $G\ge2$,
\[
 d(G,G/2)\ \ge\ \frac{1}{16e^2\,G\,(\ln G+8)} .
\]
This also holds for simulators allowed to invent records.
\end{proposition}
The error of Parity Replay is therefore of order $1/G$, and no rule can improve on this order by more than a logarithmic factor, as proved in Appendix~\ref{app:order}. Numerical optima for $64\le G\le1024$ are close to $0.20/(G\ln G)$, but a matching upper bound is not proved.

\section{Experiments}
\label{sec:exp}
We designed five experiments. \textbf{RQ1} examines whether replay recovers the distribution of success counts of fresh groups, and \textbf{RQ2} examines whether this fidelity extends to the actual texts. \textbf{RQ3} compares training-oriented replay rules under the same measure. \textbf{RQ4} tests whether the fidelity carries over to training updates and compute budgets, and \textbf{RQ5} tests whether the method transfers to code generation and to a quality measure that was not used for filtering.

\subsection{Setup}
\paragraph{Data.}
We used two public archives of verified math rollouts. The first contains 64 responses of Qwen2.5-Math-1.5B per MATH level 4--5 test question \citep{rollouts}, which gives 2,276 questions, and the second contains 128 outcomes of the RL-trained DeepScaleR model per question on 1,060 competition questions \citep{passk}. For the text-level analysis we also used 756 questions answered by Oat-Zero, an RL-trained version of the Qwen model.

\paragraph{Protocol.}
For each prompt, we chose 16 source records, required a mixed count as the filter does, and held out eight other records as the fresh reference. Instead of drawing one split, we integrated over every disjoint split with the two hypergeometric laws, so the reference weights each prompt by its probability of being retained. The Qwen counts were cross-checked against 145,664 raw records. This design emulates the documented filter on real generations; we do not present either archive as a private production buffer.

\paragraph{Rules.}
Every rule returns eight distinct records from the sixteen stored ones. Uniform draws a random subset. Mixed complement requires only that the discarded half contains both rewards. Advantage priority adapts the prioritized replay of \citet{yoo2026} with their default exponent $1/2$, as detailed in Appendix~\ref{app:priority}. Parity Replay is Algorithm~\ref{alg:parity}, and the size-specific kernel is the certified $16\to8$ rule of Table~\ref{tab:opt}.

\subsection{RQ1: Success-Count Distribution}
\begin{table}[t]
\centering\small
\begin{tabular}{lrr}\toprule
Replay rule & Qwen & DeepScaleR\\\midrule
Number of questions & 2,276 & 1,060\\\midrule
Uniform & 5.50 & 10.68\\
Advantage priority & 18.21 & 27.04\\
Mixed complement & 3.90 & 4.74\\
Parity Replay & 0.60 & 0.72\\
Size-specific kernel & \textbf{0.13} & \textbf{0.13}\\\bottomrule
\end{tabular}
\caption{Aggregate TV in percent between the success-count distribution of eight replayed responses and that of disjoint fresh groups. Lower is better. The size-specific kernel and the priority rule were evaluated after the original comparison.}
\label{tab:archive}
\end{table}
Table~\ref{tab:archive} shows the results. Uniform subsampling distorts the success-count distribution by 5.50 and 10.68 percentage points, and our rule reduces the distortion to 0.60 and 0.72 points. In the registered comparison, it improved on the better of uniform and mixed-complement replay, with one-sided 95\% paired question-bootstrap lower endpoints of 3.17 and 3.77 points, computed from 3,000 resamples that recompute the retention weights. The size-specific kernel further reduces the distortion to 0.13 points on both archives.

As a concrete example, consider the probability that all eight answers have the same reward and hence give a zero gradient. On the Qwen archive, the fresh rate is 19.13\%. Uniform replay understates it by 5.50 points, whereas Parity Replay overstates it by 0.29. On DeepScaleR, the fresh rate is 30.48\%, and the two errors are $-10.68$ and $+0.43$ points. Advantage priority understates this rate by 16.80 and 27.04 points. These are aggregate measurements, in which discrepancies of different prompts can cancel. They test a prediction of the theory, while the worst-prompt guarantee comes from Theorem~\ref{thm:main}.

We also measured the cost of exactness. For the exact replay of Corollary~\ref{cor:abstain}, the release probabilities among retained groups were 94.52\% on Qwen and 94.68\% on DeepScaleR. A simpler exact rule, which draws one prespecified split and releases it only if its complement is mixed, had a lower coverage of 86.37\% and 80.20\%.

\subsection{RQ2: Text-Level Statistics}
\begin{table}[t]
\centering\small
\setlength{\tabcolsep}{4pt}
\begin{tabular}{lrrrr}\toprule
 & \multicolumn{2}{c}{Qwen} & \multicolumn{2}{c}{Oat-Zero}\\
Source of groups & Tokens & Err. & Tokens & Err.\\\midrule
Fresh reference & 9,137 & --- & 5,800 & ---\\
Uniform & 9,832 & $+7.6$ & 6,461 & $+11.4$\\
Advantage priority & 11,152 & $+22.1$ & 7,622 & $+31.4$\\
Parity Replay & 9,098 & $\mathbf{-0.4}$ & 5,768 & $\mathbf{-0.5}$\\\bottomrule
\end{tabular}
\caption{Tokens that enter training per candidate group when a group of eight is consumed only if both rewards occur, and the relative error (\%) with respect to disjoint fresh groups.}
\label{tab:tokens}
\end{table}
The count distribution is only a summary, so we also examined the actual completions. We budgeted the tokens that enter training when a group of eight is consumed only if both rewards occur, and Table~\ref{tab:tokens} shows the results. Uniform replay overestimated this volume by 7.6\% on Qwen and by 11.4\% on Oat-Zero, and advantage priority overestimated it by 22.1\% and 31.4\%, because both rules return too many groups that contain a minority reward. By contrast, the error of Parity Replay was within 0.5\% on both models. For a second endpoint, the length of verified demonstrations with zero for groups without a success, Parity Replay had relative errors of $-0.34\%$ and $-0.41\%$. Both text-level checks were specified after the primary count experiment.

\subsection{RQ3: Training-Oriented Replay}
The advantage-priority rule favors the minority reward of a group. When only one answer is correct, its inclusion probability is 90.89\% under priority, compared with 50\% under uniform sampling and zero under Parity Replay. As the success probability of a prompt tends to zero, a retained group almost surely has one success, while a fresh group of eight almost surely has none. Across the two archives, the excess TV of priority over Parity Replay was 17.61 points on Qwen and 26.32 on DeepScaleR, with 95\% paired question intervals of $[16.89,18.35]$ and $[24.33,28.49]$. This comparison concerns the estimation of an unfiltered group distribution, whereas \citet{yoo2026} deliberately emphasize such responses and measure their training utility, which is a different goal.

\subsection{RQ4: Training Updates and Budgets}
\label{sec:update}
In iterative self-training, replayed groups would ultimately feed gradient updates. Small TV implies small differences for bounded observations from one group, but the bias can accumulate over many groups, and a gradient with lower bias can still have larger finite-buffer error. We therefore conducted two separate tests.

\begin{table}[t]
\centering\small
\setlength{\tabcolsep}{4pt}
\begin{tabular}{lrrrr}\toprule
Model / task & $n$ & Unif. & Mixed & Parity\\\midrule
SmolLM2 / ARC-C &55&2.511&4.853&\textbf{0.280}\\
Pythia / CSQA &60&1.412&2.015&\textbf{0.114}\\
Qwen / MATH500 &99&0.415&0.148&\textbf{0.010}\\
Oat / MATH500 &99&0.163&0.054&\textbf{0.014}\\\bottomrule
\end{tabular}
\caption{Systematic error with refreshed groups, measured as the registered grid-tuned held-out solve-probability RMSE relative to fresh training, in percentage points; $n$ is the number of held-out questions.}
\label{tab:panels}
\end{table}

\paragraph{Systematic error with refreshed groups.}
We integrated the expected group-standardized reward gradient at the current parameters of each arm for 24 steps on four panels. Two panels update an answer projection on frozen language-model features, and the other two update first-token biases on verified long-form math samples. At steps 4, 8, 16 and 24, Parity Replay best reproduced the held-out solve probabilities of fresh training on all four panels, as shown in Table~\ref{tab:panels} and Appendix~\ref{app:panels}. Because these trajectories recompute the population law at each step, they isolate bias and do not test the reuse of a finite buffer.

\begin{table}[t]
\centering\small
\setlength{\tabcolsep}{4pt}
\begin{tabular}{lrrr}\toprule
Gradient source & RMSE & Solve & Scaled\\\midrule
Initial model &1.100&19.758&---\\
Exact fresh gradient &0&19.893&---\\
One fresh eight-group &1.156&19.925&0.716\\
All 16 retained &1.488&19.937&0.385\\
Uniform &0.907&19.932&0.354\\
Advantage priority &2.053&19.947&0.413\\
Mixed complement &0.829&19.860&0.714\\
Parity Replay &0.799&19.879&0.574\\
Size-specific kernel &0.796&19.881&0.558\\
\bottomrule
\end{tabular}
\caption{One full-network update on a fixed buffer. RMSE to the exact fresh-gradient model and mean solve probability are in percentage points over 96 held-out prompts. Scaled RMSE fits an oracle scalar to each held-out change vector.}
\label{tab:fixed}
\end{table}

\paragraph{One fixed buffer and all transformer layers.}
For the second test, we formed a five-action policy for Pythia-70M-deduped \citep{pythia} by normalizing the logits over the answer tokens A--E on CommonsenseQA \citep{csqa}. Each buffer contains one actual mixed group of 16 sampled answers for each of 48 training prompts, and we computed one full-batch gradient step through the entire transformer for every rule on 16 independent buffers. Appendix~\ref{app:update} gives the details. The target is the model reached by one step on the exact expected fresh gradient.

Table~\ref{tab:fixed} shows the results. The size-specific kernel and Parity Replay had the smallest RMSE, but the registered test did not pass, because the mean paired reduction of Parity Replay was only $0.108$ points against uniform and $0.030$ against mixed complement, with 95\% intervals of $[-0.062,0.262]$ and $[-0.119,0.166]$. The exact fresh step moved held-out probabilities by 1.100 points, and even one fresh group per prompt has a comparable error around that reference. Compared with advantage priority, Parity Replay reduced RMSE by 1.254 points, with an interval of $[1.091,1.401]$. However, priority had a slightly higher mean solve probability, and after fitting a separate scalar to each change vector it also had a lower RMSE than Parity Replay, 0.413 versus 0.574. The fixed-step result therefore depends partly on the update magnitude, and it provides no evidence that Parity Replay yields higher training accuracy.

\begin{table}[t]
\centering\small
\begin{tabular}{lrr}\toprule
Replay rule & Exact fresh & Sampled fresh\\\midrule
Uniform & 13.00 & 18.27\\
Mixed complement & 8.98 & 14.73\\
Parity Replay & 11.16 & 14.89\\
Size-specific kernel & 9.61 & 14.91\\
Advantage priority & 32.96 & 35.18\\\bottomrule
\end{tabular}
\caption{Mean count TV (\%) on the same 16 Pythia buffers used for the one-step update, with respect to the exact fresh law and to the sampled fresh groups. Smaller is better.}
\label{tab:bridge}
\end{table}

\paragraph{Both measures on the same buffers.}
The math archives and the neural test use different models. To connect the two measures directly, we also computed the count TV on the 16 Pythia buffers that drove the parameter updates, as reported in Table~\ref{tab:bridge}. This descriptive check was specified after we observed the archive comparison. With the exact fresh law as the reference, priority exceeded Parity Replay by 21.80 points, with a 95\% paired interval of $[19.30,24.19]$, which is consistent with its large update error. However, the mixed-complement rule had the smallest mean TV on this small panel. This is because a worst-case guarantee, which averages over the possible input groups, does not control the empirical error on one particular small buffer.

\begin{table}[t]
\centering\small
\setlength{\tabcolsep}{4pt}
\begin{tabular}{lrrr}\toprule
Budget rule & Error & Exact (\%) & Under (\%)\\\midrule
Half of source & 0.940 & 32.6 & 34.7\\
Uniform & 0.949 & 32.4 & 34.6\\
Mixed complement & 0.951 & 32.4 & 34.4\\
Parity Replay & 0.955 & 32.3 & 35.0\\
Size-specific kernel & 0.957 & 32.2 & 35.1\\
Advantage priority & 0.953 & 32.2 & 35.8\\\bottomrule
\end{tabular}
\caption{Integer microbatch budgets at 8,192 tokens per microbatch. Error is the mean absolute distance to the fresh schedule, Exact is the fraction of budgets that equal the realized count, and Under is the fraction below it.}
\label{tab:packing}
\end{table}

\paragraph{Compute budget.}
Finally, to test a practical decision, we estimated how many microbatches an operator should reserve if each retained prompt supplies eight new answers. We reconstructed a slime training dump from Qwen math responses and compared integer budgets with the original scheduler on 411 steps, as described in Appendix~\ref{app:packing}. The mean absolute errors were 0.955 microbatches for Parity Replay, 0.949 for uniform replay and 0.940 for halving the source microbatch count, as listed in Table~\ref{tab:packing}. The paired difference between the first two was $-0.006$, with a 95\% interval of $[-0.022,0.011]$, which rules out the prespecified improvement of 0.25. This is because the scheduler packs every supplied sequence according to its length, regardless of its reward, so the survivorship bias, which matters for the reward-dependent statistics of RQ1 and RQ2, had no measurable effect on this budget.

\subsection{RQ5: Code Generation and a Stronger Test}
\label{sec:code}
The previous experiments use math rollouts and statistics that are close to the filter itself. To test a different domain and a quality measure that the filter never used, we turned to code generation.

\paragraph{Setup.}
We used the archived generations of Code Llama 7B \citep{codellama} and StarCoder \citep{starcoder} on HumanEval \citep{humaneval} from the EvalPlus release \citep{evalplus}, which contains 200 programs per task at temperature 0.8. The \emph{weak} label of a program is whether it passes the original HumanEval tests, and a group of 16 programs is retained if its weak labels are mixed. The \emph{strong} label additionally requires up to 96 extra HumanEval+ inputs per task, a subset of HumanEval+ that we fixed before running any program. All programs were executed in a sandbox without network access. The target is the probability that at least one of eight fresh programs passes the strong test, which we call strong pass@8, and the reference uses the 184 programs outside the group. Every replay rule sees only the weak labels, and the returned programs are then graded by the strong test. As a control, Direct-16 grades all 16 retained programs with the strong test and applies the standard unbiased pass@$k$ estimator; in expectation it is identical to uniform replay. We also include the plug-in estimate $1-(1-a/16)^8$, where $a$ is the number of strong passers. We first inspected 36 tasks, then locked the analysis and the decision rule, and finally evaluated the remaining 125 of the 161 tasks that satisfy the eligibility rules of the execution harness. All numbers below are from the held-out tasks, integrated over every choice of the 16 source programs.

\begin{table}[t]
\centering\small
\setlength{\tabcolsep}{3.5pt}
\begin{tabular}{lrrrr}\toprule
 & \multicolumn{2}{c}{Code Llama} & \multicolumn{2}{c}{StarCoder}\\
Estimate from & Bias & $|$Err$|$ & Bias & $|$Err$|$\\\midrule
Direct-16 & $+4.61$ & 11.36 & $+6.84$ & 13.53\\
Plug-in & $+0.06$ & \textbf{10.37} & $+1.91$ & \textbf{11.79}\\
Mixed complement & $-2.84$ & 13.83 & $-3.10$ & 14.40\\
Advantage priority & $+13.61$ & 17.63 & $+17.90$ & 21.89\\
Parity Replay & $-0.20$ & 15.49 & $-0.24$ & 16.43\\
Size-specific kernel & $\mathbf{-0.03}$ & 15.47 & $\mathbf{-0.05}$ & 16.39\\\bottomrule
\end{tabular}
\caption{Estimating strong-test pass@8 from groups filtered by the weak test, on 125 held-out HumanEval tasks, in percentage points. Direct-16 equals uniform replay in expectation. Bias is the aggregate signed error over retained groups, and $|$Err$|$ is the expected absolute error of the estimate from a single group.}
\label{tab:code}
\end{table}

\paragraph{Results.}
On the held-out tasks, 13.3\% and 13.8\% of the programs that passed the original tests failed the stronger test, so the target measures something that the filter does not. Table~\ref{tab:code} shows the results. Direct-16 overestimated strong pass@8 by 4.61 points for Code Llama and by 6.84 points for StarCoder, with 95\% task-bootstrap intervals of $[3.31,6.04]$ and $[5.20,8.73]$, although it uses the strong labels of all 16 programs. With Parity Replay, the bias was $-0.20$ and $-0.24$ points. The reduction in absolute bias was 4.41 and 6.59 points, with intervals of $[3.17,5.78]$ and $[5.02,8.44]$, and the registered criterion passed for both models. The same holds for a second statistic, the probability that a fresh group contains a program that passes the original tests but fails the stronger test. For this statistic, the bias was $+1.70$ and $+2.36$ points for Direct-16, compared with $-0.04$ and $-0.06$ for Parity Replay. The count result of RQ1 also transferred, since the distortion of the weak-label count distribution was 7.94\% and 10.16\% for uniform replay, compared with 0.74\% and 0.69\% for Parity Replay.

\paragraph{Boundary.}
However, Parity Replay did not reduce the error of an estimate from a single group. Its expected absolute error per group was larger than that of Direct-16 by 4.13 and 2.90 points, with intervals of $[2.59,5.78]$ and $[1.18,4.67]$. This is because the rule removes the bias by discarding minority answers more often, which makes the estimate from one group more variable. The guarantee concerns the distribution of a replayed group, so it corrects averages over many retained groups, such as a benchmark-level pass@8, but not the estimate for one prompt. The plug-in estimate had the smallest per-group error, and its bias was small for Code Llama but not for StarCoder. Its downward Jensen bias partly offsets the survivorship bias, which gives no control over the sign or the size of the remaining bias. On the second statistic for Code Llama, for example, it was $-1.06$ points.

\section{Discussion}
\label{sec:discussion}
The results suggest a guideline for practitioners who reuse the filtered log of a self-training round. For statistics that depend on the rewards, such as the rate of informative groups or the token volume of reward-filtered data, the stored groups should not be subsampled uniformly, and Parity Replay removes most of the bias without new generations or labels. This also applies when all retained responses can be re-graded with a new metric, because, as RQ5 shows, the direct estimate from a retained group inherits the bias. The correction applies to averages over many retained groups; for a single group, Parity Replay gives a noisier estimate than the direct one. If omissions are acceptable, Corollary~\ref{cor:abstain} gives an exact alternative. In the one reward-independent setting that we tested, the packing of all supplied sequences by length, uniform subsampling was already adequate. This need not hold for every statistic that ignores the rewards, because properties of the text such as its length can still be correlated with the reward. If unfiltered rollouts or new queries to the checkpoint are available, ordinary independent draws answer the question directly, and a logger can avoid the problem altogether by also storing the rejected groups.

Rules that favor minority rewards, such as advantage priority, move the replayed distribution further from fresh sampling. This is by design and may help training, but it means that their replayed groups should not be used to estimate what fresh sampling would produce.

\section{Conclusion}
We studied the survivorship bias of filtered logs in LLM self-training with verifiable rewards. The proposed rule returns half of each retained group with a distribution close to that of fresh rollouts for every problem difficulty, and half is the largest fraction that any rule can recover. On real math rollouts, it reduced the distortion of success counts and token budgets by about an order of magnitude compared with uniform subsampling, and on code generation it removed the aggregate bias of a pass@8 estimate under a stronger test. In future work, we plan to test whether such debiased replay improves a policy over several rounds of self-training, and to extend the analysis to non-binary rewards.

\section*{Limitations}
This study has several limitations. First, our guarantee assumes independent rollouts at a fixed prompt and checkpoint, a binary verifier and exactly the mixed-reward filter, so other sampling schemes or filters require a different analysis. Second, the experiments use public rollouts of small math and code models, which may limit the generalizability of the findings to larger models, other domains and production buffers. Third, we measure fidelity to fresh sampling rather than downstream accuracy, and Parity Replay corrects averages over many groups but not the estimate from a single group. Future research could test whether replayed groups improve a policy over several rounds of self-training. Further work may also close the gap between the $1/G$ error of Parity Replay and our $1/(G\log G)$ lower bound.

\section*{Ethical Considerations}
Filtered training logs can overstate how often a model succeeds on hard questions, and our method corrects this without generating new answers. Replaying full responses, however, also preserves any sensitive text they contain.

\paragraph{Use of AI assistants.}
The authors formulated the research question, chose the research direction, and reviewed and approved the final manuscript. Codex, Claude Code and DeepSeek were used as assistants for literature search, derivations, experiments, code and drafting. Theorems were checked with exact identities or rational certificates, the main results were reproduced with independent code, and every reference was checked against its source. The authors take full responsibility for the content of this paper.

\bibliography{references}

\appendix
\input{appendix}
\end{document}

%% file: appendix.tex
\section{Proofs for Section~\ref{sec:method}}
\label{app:proofs}
\subsection{Upper bound of Theorem~\ref{thm:main}}
Consider first an unfiltered group that is partitioned before the rewards are observed. Its two halves are independent. Let $A$ be the event that the discarded half has odd parity. Because the discarded half has even size, $A$ implies $E$, and conditional on $A$ the returned half has exactly the law $P^m$. When we instead force a return from the stored group, the only difference lies in the distribution of the original count. Global acceptance tilts the retained distribution by $r_k=\Prb(A\mid K=k)$, while, given $k$ and acceptance, both schemes output the same law.

To bound this tilt, we mark the two halves with opposite signs. The expected product of the signs at the $k$ positives is the central Krawtchouk coefficient \citep{griffiths},
\[
 1-2r_k=\frac{[z^k](1-z^2)^{G/2}}{\binom Gk}.
\]
This coefficient vanishes at odd $k$, and at $k=2j$ its magnitude is $\binom{G/2}{j}/\binom G{2j}$. Since the ratio of successive magnitudes is $(2j+1)/(G-2j-1)$, symmetry puts the interior maximum at $k=2$ or $G-2$, with value $1/(G-1)$. Thus $a\le r_k\le b$ for every retained group, and the mean number of proposals is at most $1/a$. If a likelihood tilt $R\in[a,b]$ has mean $t$, tilting changes TV by $\E|R-t|/(2t)$. We bound its maximum by maximizing $(t-a)(b-t)/((b-a)t)$ over $t$ with the chord bound for the absolute value, and the maximum occurs at $\sqrt{ab}$. Passing both count laws through the same output kernel then proves the upper bound, and projection gives all smaller output sizes. Appendix~\ref{app:round} treats rounding.

\subsection{Converse of Theorem~\ref{thm:main}}
We use binary trajectories and let $p\downarrow0$. In the limit, the input is a single uniformly positioned success and the target is all zeros, so an arbitrary output simulator with uniform error $e$ can include a success with probability at most $e$ on this input. At another $p$, the singleton stratum has mass
\[
 u_G(p)=\frac{Gp(1-p)^{G-1}}{1-(1-p)^G-p^G}.
\]
Thus the probability that the simulator produces any success is at most $1-u_G+u_G e$. Since the iid target gives $1-(1-p)^m$, we obtain
\begin{equation}
 e\ \ge\ \frac{u_G(p)-(1-p)^m}{1+u_G(p)} . \label{eq:lower}
\end{equation}
This witness applies even to simulators that are allowed to invent records, and continuity justifies the endpoint limit in this finite binary subexperiment. Setting $p=\lambda/G$, the limiting numerator is $\lambda/(e^\lambda-1)-e^{-r\lambda}=(r-1/2)\lambda+O(\lambda^2)$. Hence, for any fixed $r>1/2$, some fixed small $\lambda>0$ makes the lower bound positive. For example, at $G=64$ the half-rate bound is below $0.80\%$, whereas a three-quarter output has worst-case error above $7.75\%$ (before rounding; see Appendix~\ref{app:round}).

\subsection{Relation to data thinning}
\citet{neufeld} split observations from convolution-closed families into independent parts, and \citet{dharamshi} characterize generalized thinning through a conditional kernel given a sufficient statistic. For the limiting successful count in our setting, a Poisson$(\lambda)$ variable conditioned to be positive, the probability generating function factors as
\[
 \frac{e^{\lambda z}-1}{e^\lambda-1}
 = e^{\lambda(z-1)/2}
    \frac{\sinh(\lambda z/2)}{\sinh(\lambda/2)} .
\]
The two factors are an ordinary Poisson$(\lambda/2)$ and an independent Poisson$(\lambda/2)$ conditioned to be odd, and conditional splitting of their sum is parameter free. In fact, the boundary calculation already gives the largest independent Poisson factor. Removing a Poisson$(s\lambda)$ factor leaves a series proportional to $e^{-sx}(e^x-1)$ at $x=\lambda z$, and its quadratic coefficient $1/2-s$ must be nonnegative. We credit this exact boundary calculation to the general thinning principle. However, it concerns an independent additive remainder in a limiting count model, and it supplies neither a uniform finite-$G$ error bound for actual trajectories nor a converse for arbitrary kernels.

\subsection{Proof of Theorem~\ref{thm:exact}}
In odds $t=p/(1-p)$ the normalizing polynomial of the internal counts is $D(t)=(1+t)^G-1-t^G$. After averaging an arbitrary kernel over input order, the probability of an all-positive output is $B(t)/D(t)$ for some polynomial $B$. An exact output forces $B(t)(1+t)^m=t^mD(t)$ for all $t>0$, and hence as polynomials. Coprimality then implies that $(1+t)^m$ divides $D(t)$. At $-1$, $D(-1)=-1-(-1)^G$, and for odd $G$ this is a simple root since $D'(-1)=-G$. To realize one record at odd $G$, we choose the positive class with probability
\[
 c_k=\frac{k}{G}-\frac{(-1)^{k-1}}{\binom Gk},
\]
and then sample uniformly from the chosen class. For $1\le k<G$, $\binom Gk\ge G$ gives $0\le c_k\le1$. Because the coefficient of $t^k$ in $tD(t)/(1+t)$ is $\binom Gk c_k$, the output success probability is exactly $p$, and sampling within class restores the full conditional trajectory law.

The obstruction uses the familiar coefficient method for unbiased estimation in truncated families \citep{trunc}. It is also a conditioned, fixed-sample analogue of the Bernoulli-factory problem \citep{keane,nacu}, whose standard formulation permits further independent $p$-coin flips; Bernstein-positive polynomial approximations are a central tool in that literature \citep{holtz}. Here the obstruction separates the exact problem from the approximate one. Exact thinning asks for independent parts with a sufficient reconstruction, and even the weaker requirement of one correct marginal fails at $G=16$, although eight trajectories can be returned with small uniform error.

\subsection{Reduction to count kernels}
\label{sec:thin}
A finite kernel can improve on parity. After symmetrizing the output order, the binary subexperiment requires only a row-stochastic matrix $H_{kj}$ with $\max(0,k+m-G)\le j\le\min(k,m)$. Conversely, any such matrix lifts to trajectories by selecting each class uniformly and shuffling. Given $j$, both the target and the lifted law have a uniformly ordered label string and the same product of class-conditional trajectory laws, and the count $j$ is measurable from the output. The lifted joint TV therefore equals the count TV at each $p$, so optimizing these matrices gives exactly $d(G,m)$, including for arbitrary trajectory laws. Table~\ref{tab:opt} bounds this optimum with rational witnesses on the continuum.

\section{Rounding, finite bounds and exact abstention}
\label{app:round}
Let $G'=4\lfloor G/4\rfloor$ and choose $G'$ random input positions. If these positions are mixed, we apply the parity construction to them. Under the original iid experiment, a mixed subset already implies $E$, so its conditional law is the correct mixed-$G'$ law. If the subset is homogeneous, we return any ordered subset of $G'/2$ distinct stored records. For $G'>G/2$, at most one label class could have been omitted altogether, and for each given mixed input, omitting that class requires omitting one specified index, which happens with probability $(G-G')/G$. The extra TV cost is therefore at most $3/G$. Appendix~\ref{app:order} proves a lower bound of order $1/(G\log G)$ on the optimal error at the half rate; numerical optima suggest that this order is attained, but a matching upper bound is not proved. Note that the threshold is a statement about a limiting fraction; it does not specify an optimal lower-order correction in $m$.

For $G=64$, the two finite witnesses quoted in the text use $a,b$ of Theorem~\ref{thm:main} and $p=0.02225$ in Eq.~\eqref{eq:lower} with $m=48$, respectively. For the exact selective sampler, the elementary identity is, for any trajectory event $B$,
\[
 \Prb(\text{release},X_{\rm out}\in B\mid E)
   =\frac{\Prb(A\mid E)}{b}\,P^m(B).
\]
The release probability varies with $P$, and releasing several subsets of the same source group does not produce independent groups.

\section{The order of the half-rate error}
\label{app:order}
This appendix proves Proposition~\ref{prop:order}.

\begin{proof}
Put $m=G/2$ and use binary trajectories. Fix any simulator with uniform error $\varepsilon$, and let $\sigma_k\in[-1,1]$ be the expected value of $(-1)^J$ given $K=k$ and a uniformly ordered input, where $J$ is the number of output successes. The target gives $\E(-1)^J=(1-2p)^m$, and a statistic bounded by one changes its mean by at most $2\TV$. Write $q_p(k)$ for the retained count law and $Z(p)=1-(1-p)^G-p^G$. Then
\[
 N(p)=Z(p)\Bigl(\sum_{k=1}^{G-1}\sigma_k q_p(k)-(1-2p)^m\Bigr)
\]
is a polynomial with $|N(p)|\le 2\varepsilon Z(p)\le2\varepsilon Gp$ on $(0,1/2]$.

Write $\sigma_k=(-1)^{k+1}(1-2\beta_k)$ with $\beta_k\in[0,1]$, so that $\beta\equiv0$ is parity. With $u=(1-2p)^m$ and $v=(1-p)^G+p^G$, the parity terms sum to $v-u^2$, so that $N=E+W$ with
\begin{gather*}
 E=(1+u)(v-u),\qquad \gamma_j=\sum_{k\le j}\binom jk\beta_k,\\
 W=2\sum_{j=1}^{G}\binom Gj\gamma_j(-p)^j,
\end{gather*}
using $\binom Gk\binom{G-k}{i}=\binom G{k+i}\binom{k+i}k$. Write $N(p)=\sum_j\nu_jp^j$. The linear coefficient of $v-u$ is $2m-G=0$. For $G\ge4$ its quadratic coefficient is $\binom G2-4\binom m2=G/2$, hence $E=Gp^2+O(p^3)$; for $G=2$ the term $p^G$ adds $p^2$, and $E=4p^2-4p^3$. In both cases the quadratic coefficient of $E$ is at least $G$, so, since $\gamma_2\ge0$, every simulator has $\nu_2\ge G$. This is the sign obstruction, because matching the target to first order would require $\gamma_2<0$, that is, negative kernel mass.

The absolute coefficients of $1$, $u$, $(1-p)^G$ and $p^G$ are each at most those of $e^{Gp}$, so those of $E$ are at most those of $6e^{2Gp}$. Since $0\le\gamma_j<2^j$, we get $|\nu_j|\le8(2G)^j/j!$. Fix $n\ge2$ and $0<a\le G/2$, and let $t(p)=\sum_{j=1}^n\nu_jp^{j-1}$. On $[0,a/G]$,
\begin{align*}
 |t(p)|&\le\Bigl|\frac{N(p)}p\Bigr|+\sum_{j>n}|\nu_j|\Bigl(\frac aG\Bigr)^{j-1}\\
       &\le 2\varepsilon G+G\tau,\\
 \tau&=\frac8a\sum_{j>n}\frac{(2a)^j}{j!}.
\end{align*}
Markov's inequality on an interval of length $a/G$ bounds $t'(0)=\nu_2\ge G$ by $2(n-1)^2(G/a)\sup|t|$. Therefore
\[
 2\varepsilon\ \ge\ \frac{a}{2(n-1)^2G}-\tau .
\]
Take $n=\lceil\ln G\rceil+8$ and $a=(n+1)/(2e^2)$. By Stirling's formula, the first tail term is at most $e^{-(n+1)}/\sqrt{2\pi(n+1)}$, and the tail ratios are below $e^{-2}$. Thus $\tau$ is at most half the leading term whenever $e^{n+1}\ge 59.1\,e^4G$, which $n\ge\ln G+8$ ensures. Hence $2\varepsilon\ge(n+1)/(8e^2(n-1)^2G)\ge1/(8e^2G(\ln G+8))$, since $n-1\le\ln G+8$.
\end{proof}

The logarithm arises as follows. To make the truncation error smaller than $1/G$, the degree must be $n\asymp\ln G$. The interval length $a$ may grow in proportion to $n$, so the endpoint Markov factor $n^2/a$ is of order $n$. The optimized kernels show the matching mechanism. Near $k\approx\ln G$, they depart from parity by order one with smoothly varying sign-alternating corrections, and these corrections nearly cancel in the Poisson regime while offsetting the forced quadratic term. We have not proved the matching upper bound $O(1/(G\log G))$. Even after optimizing $n$ and $a$, the bound is about $20$ to $30$ times smaller than the numerical optimum for $64\le G\le1024$. Exact rational checks of the identities in the proof for $G\le16$, together with evaluations of the bound, are provided in the supplementary script \texttt{lower\_bound\_check.py}.

\section{Computing certified finite kernel bounds}
\label{app:lp}
Let $s_i(k)$ denote the doubly truncated binomial count probability at a grid point $p_i$, using the limiting singleton count at each boundary, namely one success at zero and one failure at one, and let $t_i(j)$ be the ordinary $m$-binomial target. A finite linear program minimizes the maximum event excess of $s_iH-t_i$ subject to the row constraints in Section~\ref{sec:thin}. We added violated output-count subsets as cutting planes and rounded a feasible sampler to rational probabilities on the same support. The solver only proposes candidates, and two certificates then use exact rational arithmetic.

For the lower bound, we take any probability weights $w_{iA}$ supported on grid points and events $A\subseteq\{0,\ldots,m\}$. For any stochastic kernel, the worst-case TV dominates the weighted average event excess, and minimizing this linear functional over stochastic rows gives
{\small\[
 \sum_k \min_{j\ {\rm feasible\ at}\ k}
     \sum_{i,A}w_{iA}s_i(k)\mathbf{1}_{j\in A}
       -\sum_{i,A}w_{iA}t_i(A).
\]}
The witnesses are rationalized nonnegative weights that sum to one. For the upper bound, we write $B^n_i(p)=\binom ni p^i(1-p)^{n-i}$ and cancel the common $p(1-p)$ in the retained distribution. Its denominator $D_*(p)$ has Bernstein coefficients $\binom G{i+1}/\binom{G-2}i$ of degree $G-2$, and its numerator for output $j$ has the same coefficients multiplied by $H_{i+1,j}$. We elevate to degree $G-2+m$ and subtract the coefficients of $D_* B^m_j$ to obtain a signed vector $v_\ell$ at each Bernstein index. Writing $d_\ell>0$ for the elevated denominator coefficients, the signed error at any $p$ is a convex combination of $v_\ell/d_\ell$, so $\max_\ell\lVert v_\ell\rVert_1/(2d_\ell)$ bounds TV on the continuum. Four dyadic subdivisions by de Casteljau's identity tighten this bound without approximating any coefficients. The grid spacings are $1/96$ at $G=8$ and $1/48$ at $G=16$. The released rational kernel, event weights and verification code are sufficient to check Table~\ref{tab:opt} independently of the solver. We also checked the finite exact identities of Theorem~\ref{thm:exact} coefficient by coefficient for $3\le G\le65$.

\section{Rollout archives and population-update panels}
\label{app:panels}
For a prompt with $h$ successes among $n$ stored records, the source count is hypergeometric with population $(n,h)$ and sample size 16. Given $0<k<16$, the disjoint target count is hypergeometric with population $(n-16,h-k)$ and sample size eight. We summed the source-conditional count differences across prompts and then took TV, normalizing by the total selection mass. To evaluate text-length payloads, the mean lengths within each prompt and reward class are sufficient, because the procedure is exchangeable within class. The Qwen and Oat releases contain actual completions, and the independent DeepScaleR release supplies per-prompt success totals for OlympiadBench, Gaokao, AMC and AIME; its generator seeds and immutable model revisions are unavailable. All archive estimates use the released scoring conventions.

In the 24-step experiments, let $j$ be the number of positives. With binary advantages standardized by the group population standard deviation, the expected gradient given $j$ equals $\sqrt{j(8-j)}/8$ times the positive-minus-negative conditional mean policy score, which is zero at either endpoint. At each step, we computed the expectation under each method at its own current policy, and the reference uses the unconditioned binomial law. The answer projections use fixed hidden states and choice rewards. For the two opening-bias panels, conditional solve rates for each first token were estimated from verified long-form rollouts and held fixed as the initial-token probabilities changed, so these panels support only a restricted first-token intervention.

Table~\ref{tab:panels} reports the registered grid-tuned results. All arms start at the same checkpoint, and the reference step gives an initial centered-logit change of $0.05$ in the policy-weighted RMS metric of the linearized update. We compared eleven multipliers from 0.5 to 2 on calibration questions. The held-out reference changes are 12.18, 13.28, 16.17 and 1.53 points RMS. Optimizing over a continuous interval $[0.35,2.3]$ is a post hoc check of scale sensitivity. Research on earlier panels informed the problem formulation, and the reported intervals concern these particular experiments without adjusting for the broader search over research questions.

\section{Fixed-bank experiment and reproduction}
\label{app:update}
We used Pythia-70M-deduped and the official CommonsenseQA train and validation splits, both identified by immutable revision in the supplementary material. After filtering to five valid choices and a maximum prompt length of 256 tokens, we ranked question IDs by a salted SHA-256 digest and took the first 48 train and 96 validation questions. The model reads the question, five lettered options and an answer cue, and the categorical response is one token sampled from the logits of the five letters. The verifier checks equality to the known correct option. We chose this diagnostic because it permits an exactly computable fresh reference and has no free-form solution text.

For a represented question, we generated $K$ under its conditional binomial law and, conditional on $K$, sampled the $16-K$ incorrect choices under the policy restricted to incorrect answers. This gives an exact draw of the histogram from the filtered categorical model, and the histogram is sufficient for all the gradients we use. A separate multinomial group supplies the fresh-eight finite-bank baseline. Given the fixed archive histogram with $k$ successes, let $v$ be the correct-choice one-hot minus the empirical distribution of wrong choices. For each replay rule, the logit-gradient coefficient is $v\sum_j H_{kj}\sqrt{j(8-j)}/8$, while the reference uses the exact wrong-choice policy in $v$ and binomial weights. We backpropagated each set of coefficients through the original transformer, applied a single SGD step, and evaluated the changed network, scoring correctness probabilities with the new five-token softmax.

All arms use step size $2^{-19}$, which is the first value in a halving sequence that keeps the centered training-logit displacement at or below 0.10 under the reference update, where the observed value was 0.0643. The sixteen banks use consecutive seeds beginning at 1124100. Twenty thousand paired bootstrap resamples of banks give the intervals in Section~\ref{sec:update}, conditional on the fixed 48/96 prompts, and both lower endpoints were required to be positive. No prompt-population confidence interval is implied. Integrating over subsets removes extra within-bank Monte Carlo noise for every subset baseline, whereas the all-16 baseline uses the native standardized gradient. The diagnostic scalar in Table~\ref{tab:fixed} is fit separately for each bank and arm to the held-out probability-change vector after training, so it serves only as an oracle sensitivity check. The size-specific kernel was scored later on these same banks.

The supplementary material includes a record-level sampler, numeric certificates, per-prompt archive statistics, held-out predictions for every neural bank, the protocol frozen before fixed-bank scoring, and scripts for both cached and from-checkpoint reproduction. The earlier open-ended generation and the new constrained-answer experiment have distinct provenance, and no sampling API is needed to reproduce the reported measurements.

The median initial gold probability on the 48 training prompts is 0.119, with a range of 0.033 to 0.679; four are below $1/16$ and none is above $15/16$. The neural diagnostic therefore includes some relatively rare successes, but it gives little weight to the extreme prompts responsible for the uniform converse. The unit of replication in the paired intervals is a bank, not a new model or benchmark.

\section{Advantage-prioritized replay under a fixed record budget}
\label{app:priority}
\citet{yoo2026} sample stored responses using their absolute birth advantages, retain the signed advantages for training, and combine older responses with a fresh batch. Their default training group size is eight, the replay ratio is 0.5, and the maximum age is ten steps. We transferred their priority signal to an existing group of sixteen from one prompt and checkpoint, and required every selector to return eight distinct records with equal weight per represented prompt. We implemented successive draws proportional to the remaining record weights and then averaged over these draws exactly. This adaptation fixes the within-group sampling contract; it does not evaluate their pooled buffer, warmup, age eviction, fresh data mixture or multistep optimizer.

For $p_k=k/16$ and signed binary rewards, let $s_k=2\sqrt{p_k(1-p_k)}+10^{-6}$, $a_+=2(1-p_k)/s_k$ and $a_-=-2p_k/s_k$. We fixed $w_\pm=(|a_\pm|+10^{-6})^{1/2}$ for the entire draw. The priority offset is our numerical choice, and setting it to zero or $10^{-3}$ changes the count law by at most 0.051 percentage points of TV over all $k$. After drawing $j$ successes in $t$ selections, the probability of a positive next draw is
\[
 \frac{(k-j)w_+}{(k-j)w_+ +(16-k-t+j)w_-}.
\]
Iterating eight transitions gives a row $H_{kj}$ of the output count kernel, which we checked against the Wallenius distribution, against reward reversal, and against the hypergeometric law at zero priority exponent. We used the same disjoint archive target as in Table~\ref{tab:archive}. The priority-minus-size-specific differences are 18.09 and 26.91 points, with 95\% intervals of $[17.34,18.85]$ and $[24.86,29.10]$, where each interval resamples entire questions 3,000 times and recomputes both methods, their target and the retention weights.

For $k=1$, put $\omega=w_+/w_-$. The probability of selecting the unique success is $1-\prod_{t=0}^{7}(15-t)/(15-t+\omega)$, which equals 0.90893 at the default priority. As the unknown success probability decreases to zero, the event that the returned group contains a success gives this limiting discrepancy from the fresh target. This value lower-bounds the worst-case TV of this particular selector. On the other hand, a trainer who wants to retain an informative minority response may value exactly this behavior.

For the neural comparison, we crossed the selection rule with the advantage convention. Write $\pi$ for the five-action policy at collection, $e_y$ for the gold one-hot action, $v_-$ for the empirical action frequencies among the wrong records, and $u=\sum_j jH_{kj}/8$. Recomputing advantages on the returned eight gives the coefficient from Appendix~\ref{app:update}, while keeping the signed birth advantages gives the logit gradient
\[
 u a_+(e_y-\pi)+(1-u)a_-(v_--\pi).
\]
This gradient includes the softmax score of each action even when the sampled advantages have nonzero mean, and there is no inverse-priority correction. All arms differentiate at the collection checkpoint, where a policy likelihood ratio would equal one, and both endpoints are invariant to the order of the eight returned indices. We verified both gradient formulas by enumerating distinct subsets for five stored counts, and compared a repeated uniform arm with the original held-out predictions. The follow-up protocol, prediction arrays and paired intervals are included in the supplementary material. These outcomes were computed after the original controls were known.

\input{priority_table}

All neural contrasts in this follow-up use paired, pointwise 95\% percentile intervals over 20,000 resamples of the 16 banks, and they condition on the model and on both question sets. We report training fidelity as the mean over banks of the within-bank held-out RMSE to the expected fresh-gradient step, and the mean solve probability in Table~\ref{tab:birth} is a separate descriptive outcome.
Under uniform selection $u=k/16$, so averaging a subset gradient with stored advantages recovers the all-sixteen gradient up to its numerical standardization offset.

Compared with the size-specific rule, priority increased the fixed-step RMSE by 1.258 points under recomputed advantages and by 2.320 under stored advantages, with 95\% intervals of $[1.096,1.404]$ and $[2.143,2.480]$. Changing only the advantage convention of priority from recomputed to stored increased its RMSE by 1.107 points, with an interval of $[1.036,1.172]$. All 1,536 repeated uniform predictions agreed exactly with the original run. These intervals characterize variation across independently drawn buffers for the same questions.

\section{A decision on a retained-only training file}
\label{app:packing}
\paragraph{Training file and consumer.}
In slime revision \texttt{e3b669f}, the GLM and MiniMax example launchers select the strict nonzero-reward-spread filter, and the collector omits rejected groups from its accepted output. With the all-samples hook turned off, the training debug writer serializes the accepted records, and the documented training-only reload bypasses generation. For complete global batches with optional subsampling turned off, its scheduler assigns every supplied record exactly once \citep{slime}. The supplementary material links the filter, writer, loader, end-to-end debug test and scheduler. Other logging paths behave differently. The single-controller full training dump of NeMo RL contains consumed samples, while pre-filter summaries are logged separately \citep{nemo}. ROLL documents rejection from training batches \citep{roll}, but this alone leaves the contents of an external log undetermined. These sources establish that the workflow is available; however, we could not verify how often users receive only this artifact or request the following change of group size.

\paragraph{A reference behind the filter.}
We used the MATH training split of the public Qwen archive \citep{rollouts}, in which each of 3,992 eligible prompts had 64 indexed answers from one run. A prompt-specific permutation assigned 16 answers to the input and set aside six disjoint groups of eight. The binary filter retained 3,283 prompts, and only their 16 labeled source records were visible to the planner. We stored the recommendations and their hashes before scoring the 48 held-out answers per prompt. All held-out groups on these prompts counted, including 3,378 with tied rewards. Sorting the represented IDs by a separate hash gave 410 steps of eight prompts and one step of three, and we set the global batch size to the number of responses in each step so that even the last step was fully consumed.

We also ran the pinned slime filter on the 3,992 source groups, and its retained IDs matched the analyst file exactly. Its native training-file writer and full loader round-tripped the answer text, labels and row identity of all 128 source records in one complete step.

\paragraph{Decision and controls.}
At a fixed token cap, we predicted an integer microbatch count for a fresh step with the same prompt roster. For each step, each method sampled 512 possible complete files and chose the lower median packed count, which minimizes the empirical absolute error. All methods shared random numbers, chose eight distinct records per prompt, and randomized the within-prompt order. The direct control packs the entire observed source, halves its count and rounds up. We used full prompt-plus-completion token lengths and first-fit packing in file order, with data, context and virtual pipeline parallel sizes of one and FLOP balancing disabled. We verified all $411\times6\times3=7{,}398$ fresh schedules against the pinned upstream scheduler, including one-to-one record coverage. This experiment measures scheduled microbatches only; GPU time, peak memory, optimizer updates and online batch refills were outside its scope.

We first averaged the six losses within each step and then gave the steps equal weight, and the intervals resample steps 10,000 times. Relative to the direct control, parity reduced the mean absolute error by $-0.015$ microbatches, with a 95\% interval of $[-0.032,0.002]$. At caps of 4,096 and 16,384 tokens, the corresponding parity reductions relative to uniform were $-0.040$ and $-0.009$, with intervals of $[-0.067,-0.015]$ and $[-0.022,0.002]$, and using 256 replay draws at the primary cap gave $-0.008$, with an interval of $[-0.024,0.007]$. Our practical criterion required a reduction of 0.25 over uniform and positive lower bounds against both uniform and the direct control, whereas the primary upper bound was only 0.011.

The log and the reference are two views of public generations at one checkpoint, and we did not obtain private pre- and post-filter dumps from a deployment. We applied only the binary filter. Completion-order selection among excess groups, missing prompt IDs, changing policies and selective trace logging can induce additional bias. The original debug file itself can be scheduled exactly; our uncertainty concerns a hypothetical redraw for the represented prompts.

%% file: priority_table.tex
\begin{table}[ht]
\centering\small\setlength{\tabcolsep}{3.5pt}
\caption{One full-network step on identical banks. RMSE from the fresh-gradient model and mean held-out solve probability are in percentage points. Each column pair uses the same advantage convention for every selector.}
\label{tab:birth}
\begin{tabular}{@{}lrrrr@{}}\toprule
& \multicolumn{2}{c}{Returned eight} & \multicolumn{2}{c}{Stored sixteen}\\
Selector & RMSE & Solve & RMSE & Solve\\\midrule
Uniform & 0.907 & 19.932 & 1.488 & 19.937\\
Odd complement & 0.799 & 19.879 & 0.836 & 19.900\\
Size-specific & 0.796 & 19.881 & 0.840 & 19.900\\
Advantage priority & 2.053 & 19.947 & 3.161 & 20.005\\
\bottomrule\end{tabular}
\end{table}